\documentclass[10pt,twocolumn,letterpaper]{article}

\usepackage[T1]{fontenc}
\usepackage{cvpr}

\usepackage{graphicx}
\usepackage{amsmath}
\usepackage{amssymb}
\usepackage{amsthm}
\usepackage{booktabs}
\usepackage{multirow}
\usepackage{xcolor}
\usepackage{caption}
\usepackage{cuted}
\usepackage{tikz}
\usepackage{pgfplots}
\usepgfplotslibrary{fillbetween}
\pgfplotsset{compat=1.16}
\usetikzlibrary{arrows.meta,positioning,fit,backgrounds,calc,shapes.geometric,decorations.pathreplacing}

\definecolor{cvprblue}{rgb}{0.21,0.49,0.74}
\usepackage[pagebackref,breaklinks,colorlinks,allcolors=cvprblue]{hyperref}

\def\confName{CVPR}
\def\confYear{2027}

\newcommand{\Dec}{\mathcal{D}}
\newcommand{\Sel}{\Sigma}
\newcommand{\Ans}{\Phi}
\newcommand{\Isel}{\iota_{\mathrm{sel}}}
\newcommand{\Ians}{\iota_{\mathrm{ans}}}
\newcommand{\Itot}{\iota_{\mathrm{tot}}}
\newcommand{\hIsel}{\hat{\iota}_{\mathrm{sel}}}
\newcommand{\hIans}{\hat{\iota}_{\mathrm{ans}}}

\newtheorem{theorem}{Theorem}

\newtheorem{proposition}[theorem]{Proposition}
\newtheorem{corollary}[theorem]{Corollary}
\theoremstyle{definition}
\newtheorem{definition}[theorem]{Definition}
\newtheorem{assumption}[theorem]{Assumption}

\title{Deciding Sets and Exact Tests for Comparing\\
Long-Video Frame Selectors}

\author{Hasan Yazar$^{1}$ \qquad Mehmet Tuncel$^{1}$ \qquad Hasan Kurban$^{2}$\\
$^{1}$Istanbul Technical University \qquad $^{2}$Hamad Bin Khalifa University}

\begin{document}
\maketitle

\begin{strip}
\centering
\includegraphics[width=\textwidth]{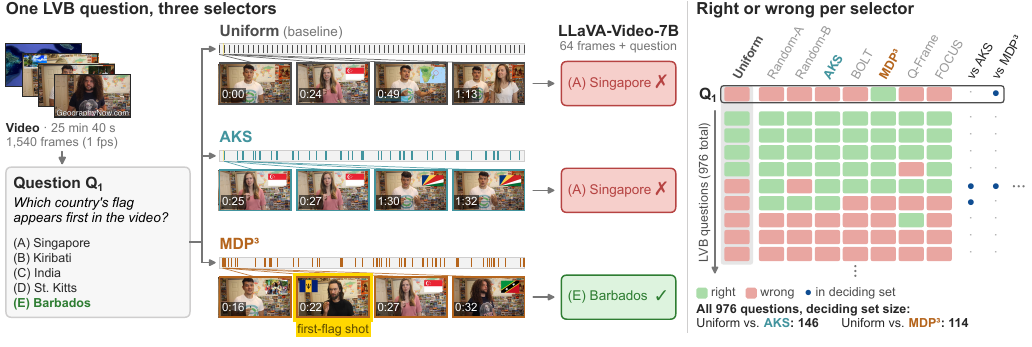}
\captionof{figure}{\textbf{Only the deciding set produces an accuracy gap.}
One LongVideoBench (LVB) question $Q_1$, answered by LLaVA-Video-7B from $64$ frames picked by
each selector. Uniform and AKS share only $4$ of $64$ frames yet give the same wrong answer, so
$Q_1$ adds nothing to their gap. MDP$^3$ picks a frame from the first-flag shot and answers
correctly, so $Q_1$ enters the Uniform--MDP$^3$ deciding set. Right: all eight selectors on
$Q_1$ and nine more LVB questions, from all-right to all-wrong. Dots mark the deciding
sets of $2$ of the $28$ pairs.}
\label{fig:teaser}
\end{strip}

\begin{abstract}
{\let\thefootnote\relax\footnotetext{\raggedright Preprint. Correspondence to
yazar22@itu.edu.tr, hkurban@hbku.edu.qa.}}
Long-video QA models see a few dozen frames out of thousands, and new frame selectors
often lead by only a few accuracy points. Yet comparisons rarely report how many
questions produce these gaps or whether they survive rewording. We trace each gap to
its \emph{deciding set}, the questions one selector answers correctly and the other
misses. Within a selector family, we derive bounds on accuracy gaps and
their item-sampling standard errors from the share of questions whose model answers
vary across that family. Across eight selectors with LLaVA-Video-7B at $64$ frames,
deciding sets contain only $9$--$21\%$ of questions on LongVideoBench (LVB) and
Video-MME long. After Holm correction, no pair of query-aware selectors differs
significantly on either benchmark. The only significant gaps occur in three of the
$28$ pairs on LVB, all favouring FOCUS over query-blind baselines.
Rewording changes $9$--$12\%$ of answers even with fixed frames, but item
resampling affects rankings more than rewording. On LVB, gaps exceed combined
item-and-wording uncertainty for
over half the pairs when answers depend on a single video moment, but for none on
general questions. For unresolved comparisons, we assess individual selectors using
an exact random-frame test against frames drawn from the
same parts of the video. On LVB, only FOCUS narrowly passes this test. We recommend that
selector papers report deciding-set sizes, paired uncertainty and wording controls.
\end{abstract}

\section{Introduction}
\label{sec:intro}

Under a limited frame budget, long-video QA systems must choose which frames the
model sees. Query-aware selectors use the question to guide this choice, as in
SeViLA~\cite{yu2023sevila} and VideoTree~\cite{wang2025videotree}.
New selectors continue to be
proposed~\cite{tang2025aks,sun2025mdp3,zhang2025qframe,zhu2026focus,guo2025logicinframes,tang2026tspo},
but comparisons typically focus on accuracy at a fixed frame budget~\cite{tang2025aks},
often with leads of only a few percentage
points~\cite{wang2025videotree,tang2025aks}.

An accuracy gap comes entirely from questions that one selector answers correctly
and the other misses, which form the \emph{deciding set}. TempCore reports that frame
choice does not matter for many items, although relevant frames raise
average accuracy on long videos~\cite{anon2025tempcore}. A controlled study finds
large gains from frame selection across models and frame
budgets~\cite{anon2026selectcompress}. Assessing a particular comparison requires its
per-question outcomes and their uncertainty. We study the size and membership
of its deciding set.

\noindent\textbf{Contributions.}
\begin{enumerate}\itemsep1pt
\item \textbf{Deciding-set analysis of selector comparisons.}
Across eight selectors and two benchmarks at $64$ frames, deciding sets contain only
$9$--$21\%$ of questions, and after Holm correction no two query-aware selectors
differ significantly.
\item \textbf{Theoretical bounds on accuracy gaps and uncertainty.}
For a specified selector family, model and frame budget, the share $\pi$ of questions
whose answers vary across the family bounds every pairwise gap by $|\Delta_{AB}|\le\pi$
and its standard error under i.i.d.\ item sampling by
$\mathrm{SE}_{\mathrm{item}}\le\sqrt{\pi/N}$ (Proposition~\ref{thm:cap}, Corollary~\ref{cor:se}).
\item \textbf{A cross-over design and a resolution ratio.}
A cross-over design separates the effect of rewording on frame selection from its
effect on the answerer. A resolution ratio compares the average accuracy gap with
combined item-and-wording uncertainty. Both enter our reporting protocol.
\item \textbf{An exact random-frame test for individual selectors.}
When pairwise comparisons do not distinguish selectors, an exact test compares each
selector with random frames drawn from the same parts of the video. It needs no rival
selector, and its $p$-value is valid at any sample size under its null. It detects a
constructed positive control, and only FOCUS passes among six selectors on LVB.
\end{enumerate}

\section{Related Work}
\label{sec:related}

\noindent\textbf{Frame selection and evidence changes.}
Selectors differ in how they pick frames: by splitting the video hierarchically, by
scoring frames against the question, by ranking frames jointly, by bandit exploration,
or by a learned policy~\cite{wang2025videotree,tang2025aks,sun2025mdp3,zhang2025qframe,zhu2026focus,guo2025logicinframes,tang2026tspo}.
Other methods also adapt the number of frames~\cite{eltahir2026gridprobe,anon2026ecoframe,anon2025videorts}.
Further work changes or reuses the selected evidence: it edits it to test whether
answers depend on it~\cite{anon2026carve}, combines answers over several frame
subsets, either at inference~\cite{anon2025vps} or as a training signal at test
time~\cite{anon2026ttavid}, tests whether questions need temporal
information~\cite{anon2025tempcore}, or routes a question to a second model when
repeated answers of one model disagree~\cite{anon2026disagree}.
We propose no new selector. Instead, we give a theoretical analysis of what decides a
comparison between selectors, and a test for selectors that such comparisons cannot separate.

\noindent\textbf{Question changes.}
Rewording studies in image VQA keep the image fixed and test whether the answer stays
the same~\cite{shah2019cycle}. In video, robustness benchmarks add misleading text to
the prompt or edit the video~\cite{anon2025trustvideollm,anon2025robench}. In text QA,
rewording a question changes individual answers~\cite{anon2026samequestion}, and with
retrieval it can also change which documents are retrieved~\cite{anon2026prompt}. In
image and video QA, rewording leaves the visual input unchanged. With a query-aware
selector it can also change which frames are chosen, as retrieval does for text. Our
cross-over separates this effect from the effect of wording on fixed frames.

\noindent\textbf{Paired comparisons and randomization tests.}
Comparing two methods only on the questions where their correctness differs is a
classical paired test~\cite{mcnemar1947}. It has been applied to LLM
evaluation~\cite{anon2026resolution}, and the statistical power, variance and error
bars of benchmark comparisons have been studied for NLP and
LLMs~\cite{card2020power,anon2024variance,miller2024errorbars}. We build on these tools.
Conditional randomization tests compare an observed statistic with values obtained by
redrawing one input from its known distribution given the other
inputs~\cite{candes2018panning}. We redraw frames within time
bins of the video.
Kotawala~\cite{anon2026resolution} defines a resolution ratio $q=N/N^*$, the observed
sample size over the paired sample size a level-$\alpha$, power-$(1-\beta)$ test
requires, and audits LLM leaderboards with it; $q$ accounts for item sampling
(optionally clustered), not wording variability. Our ratio $R$ needs no target power:
it compares a gap with its variability across items and meaning-preserving rewrites.
TempCore's frame
selection sensitivity~\cite{anon2025tempcore} scores each item by the accuracy change
when the most relevant frames are replaced by the least relevant ones.
Definition~\ref{def:sens} is instead relative to a named selector family, which is
what lets it cap every pairwise gap in that family.

\section{The Deciding Set}
\label{sec:deciding}

\subsection{Gap, cap and variance bound}
\label{sec:cap}

A benchmark supplies items $i=1,\dots,N$ with questions $q_i$ and correct answers $y_i$
from a finite set. A selector maps a video, a query and a budget $k$ to an
evidence set of $k$ frames; an answerer $\Ans$ maps evidence and query to an answer.
We denote the selection function of selector $A$ by $\Sel_A$, leaving the item's
video and the budget $k$ implicit and omitting the subscript when considering a
single selector.
Write $c_i^{A}=\mathbf{1}[\Ans(\Sel_A(q_i),q_i)=y_i]$.

\begin{assumption}[Determinism]\label{ass:det}
$\Sel$ and $\Ans$ are deterministic given their arguments. We check this assumption
empirically rather than prove it. The answerer always picks the most likely next token
(greedy decoding), random selectors use fixed seeds, and answering each of $50$
evidence--query pairs twice with uniform-selected frames gives identical answers
(Supplementary Material).
\end{assumption}

We compare selectors $A$ and $B$ by their accuracy gap, $\Delta_{AB}=\frac{1}{N}\sum_i(c_i^{A}-c_i^{B})$. An item on which
both selectors are correct or both incorrect contributes exactly zero. Collecting the
rest into the \emph{deciding set}
\begin{equation}
\Dec_{AB}=\{i: c_i^{A}\neq c_i^{B}\},\qquad n_d=|\Dec_{AB}|,
\end{equation}
and writing $n_{10}=|\{i: c_i^A=1,\ c_i^B=0\}|$ and $n_{01}=|\{i: c_i^A=0,\ c_i^B=1\}|$
(so $n_d=n_{10}+n_{01}$), we get
$\Delta_{AB}=(n_{10}-n_{01})/N$ and hence $|\Delta_{AB}|\le n_d/N$.

\emph{Selector papers report $\Delta_{AB}$ but rarely $n_d$, the number of questions the
comparison actually rests on.}

On some items the answer does not depend on the selected frames. The question alone
may suggest it, the relevant content may appear throughout the video, or the model may
rely on prior knowledge. If all selectors give the same answer, the item cannot enter
any pair's deciding set, so the share of items whose answers can change limits the
size of every deciding set.

\begin{definition}[Selection sensitivity]\label{def:sens}
Fix a family $\mathcal{S}$ of selectors and a budget of $k$ frames.
Item $i$ is \emph{sensitive} if two selectors $A,B\in\mathcal{S}$ lead the model to different answers,
\[
\Ans(\Sel_A(q_i),q_i)\neq\Ans(\Sel_B(q_i),q_i),
\]
and \emph{insensitive} otherwise. Let $\pi$ be the share of sensitive items.
\end{definition}

\begin{proposition}[Structural cap]\label{thm:cap}
Under Assumption~\ref{ass:det}, for every $A,B\in\mathcal{S}$ at budget $k$,
$\Dec_{AB}$ contains only sensitive items, so
$n_d/N\le\pi$ and $|\Delta_{AB}|\le\pi$.
\end{proposition}
\begin{proof}
If $i$ is insensitive, every selector in $\mathcal{S}$ leads to the same answer, so
$c_i^A=c_i^B$ and $i$ is not decisive. The two bounds follow from $n_d\le\pi N$ and
$|\Delta_{AB}|\le n_d/N$.
\end{proof}

For items drawn from a population, the same reasoning gives
$\Pr[i\text{ decisive}]\le\pi$, where $\pi$ is now the population share of sensitive
items. Corollary~\ref{cor:se} uses this form to bound item-sampling variance.

\begin{corollary}[Item-sampling variance bound]\label{cor:se}
Suppose the $N$ items are i.i.d.\ draws from the population the benchmark represents.
Write $d_i=c_i^A-c_i^B$, so that $\Delta_{AB}=\frac{1}{N}\sum_i d_i$; let
$\mu_{AB}=\mathbb{E}[d_i]$ be its population value and $p_d$ the probability that an
item is decisive. Then
$\mathrm{Var}(\Delta_{AB})=(p_d-\mu_{AB}^{2})/N\le\pi/N$, so the standard error due to
item sampling is $\mathrm{SE}_{\mathrm{item}}=\sqrt{\mathrm{Var}(\Delta_{AB})}\le\sqrt{\pi/N}$.
If the normal approximation to $\Delta_{AB}$ is used, a $95\%$ interval has half-width at most
$1.96\sqrt{\pi/N}$. This follows because $d_i^2=1$ exactly when item $i$ is decisive
and $p_d\le\pi$.
\end{corollary}

Besides Assumption~\ref{ass:det}, Corollary~\ref{cor:se} assumes i.i.d.\ items. This
is a modeling choice about what the benchmark represents. If the benchmark is instead
fixed and only its items are bootstrapped, the same formula holds with $n_d/N$ in place
of $p_d$ and $\Delta_{AB}$ in place of $\mu_{AB}$. The interval also relies on the normal
approximation, whose accuracy depends on the number of decisive items because most
items have $d_i=0$. In simulation (Supplementary Material), the $95\%$ interval
contains the true gap in $94.9$--$95.0\%$ of trials with about $20$ or more expected
decisive items, but in only $88.8\%$ with about $3$. The normal interval is therefore
reliable with at least $20$ expected decisive items, and the exact conditional
(McNemar) test is used for every pair.

The corollary also gives a sufficient sample size. Under the normal approximation,
the $95\%$ interval's item-sampling half-width is at most $\delta$ when
\[
N\ge\pi(1.96/\delta)^2,
\]
where $\delta$ is a fraction, not percentage points.

We certify an item as sensitive when the answers under five selectors
(Sec.~\ref{sec:exp}) are not all the same, write $\hat\pi$ for the certified share and
give a BCa bootstrap interval for its item-sampling uncertainty. For a pair of
certifying selectors, $n_d/N\le\hat\pi$ holds arithmetically. We leave Q-Frame and
FOCUS out of the certification so that the bound is tested empirically for pairs
involving them, not guaranteed by construction.
With the certified share $\hat\pi=0.378$ (Table~\ref{tab:cap}) as a planning value,
the half-width bound is $3.9$ percentage points at $N=976$. All bounds in this section
apply to a specified selector family, frame budget, model and benchmark. Adding
selectors cannot decrease $\pi$, so for a wider family $\hat\pi$ is only a lower bound,
and its interval covers item sampling only. The $3.9$-point bound is therefore a
planning scenario, not a measured error bar for any selector pair, and specifies
neither a necessary sample size nor the smallest gap a test can resolve.

\subsection{Wording and the cross-over}
\label{sec:phrasing}

Proposition~\ref{thm:cap} bounds the size of an accuracy gap. We now examine how that
gap changes when the questions are reworded. A query-aware selector reads the question,
so rewording can change the frames it selects. The answerer also reads the question.
Text-only LLMs change answers when a question is reworded~\cite{anon2026samequestion},
so the answerer may respond differently even when the frames are held fixed.
Either effect can move an item into or out of the deciding set.
We therefore treat the gap as a random variable over a class of meaning-preserving
rewrites and report its standard deviation across them,
$\mathrm{SD}_{\mathrm{phr}}(\Delta_{AB})$, alongside the usual item-sampling
uncertainty.

\begin{figure}[t]
\centering
\includegraphics[width=\columnwidth]{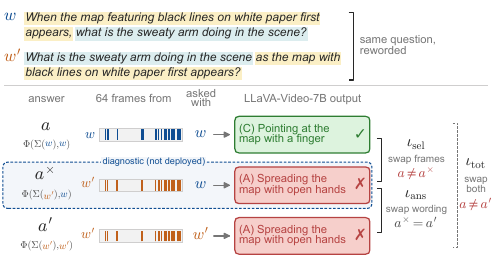}
\caption{\textbf{Cross-over design} on one LVB item and one rewrite pair
(FOCUS, LLaVA-Video-7B, $k{=}64$). $w$ and $w'$ ask the same question in
different words; the same shade marks the same phrase. Each strip marks the
positions of the $64$ frames a call receives, coloured by the wording that
selected them. The diagnostic call $a^{\times}$ pairs the frames chosen under
$w'$ with the wording $w$, so $a$ against $a^{\times}$ swaps only the frames
($\Isel$), $a^{\times}$ against $a'$ only the wording ($\Ians$), and $a$
against $a'$ both, comparing the two deployed answers ($\Itot$). Here the
answer flips when only the frames are swapped and stays the same when only the
wording is.}
\label{fig:crossover}
\end{figure}

The cross-over design compares answers while changing either the selected frames or
the question wording (Fig.~\ref{fig:crossover}). We can supply different wordings to
the selector and the answerer, allowing us to vary one input while holding the other
fixed. For two meaning-preserving wordings $w,w'$, let $a=\Ans(\Sel(w),w)$ and
$a'=\Ans(\Sel(w'),w')$ be the answers obtained when both stages use the same wording.
We also obtain a diagnostic answer $a^{\times}=\Ans(\Sel(w'),w)$ by pairing the frames
selected under $w'$ with the wording $w$.

Comparing $a$ with $a^{\times}$ changes only the frames and defines the selector-channel
disagreement rate $\Isel$. Comparing $a^{\times}$ with $a'$ changes only the wording
and defines the answerer-channel disagreement rate $\Ians$. The following bound
relates these two rates to the disagreement between the deployed answers $a$ and $a'$.

\begin{proposition}[Bounds on answer disagreement]\label{prop:chan}
Let $\Itot=\Pr[a\neq a']$ denote the disagreement rate between the answers $a$ and $a'$.
Under Assumption~\ref{ass:det},
\[
\left|\Isel-\Ians\right|\le\Itot\le\Isel+\Ians.
\]
When $\Isel>\Ians$, their difference gives a positive lower bound on the overall
answer disagreement rate.
\end{proposition}

The proof is in the supplementary material. We also measure $\Itot$ directly
(Table~\ref{tab:chan}).

The two channel rates need not add up to the total answer disagreement. For example,
changing the frames may change the answer, while changing the wording then restores
the original answer. A smaller selector-channel rate therefore does not imply that
frame selection has no effect.
A query-blind selector
returns the same frames for every rewrite, so $\Isel=0$ exactly. A nonzero
measurement there would reveal query leakage.

\subsection{The resolution ratio}
\label{sec:ratio}

The resolution ratio compares a gap with how much it would vary if both the items and
the question wording were drawn again. Each item is asked in the original wording
($j=0$) and five paraphrases ($j=1,\ldots,m-1$), giving $m=6$ phrasings. Let
$c^A_{ij}\in\{0,1\}$ indicate whether selector $A$ answers item $i$ correctly under
phrasing $j$, let $d_{ij}=c^A_{ij}-c^B_{ij}$ be the paired difference, and let
$x_j=\frac{1}{N}\sum_i d_{ij}$ be the accuracy gap under phrasing $j$.
We define the resolution ratio as
\begin{equation}
R_{AB}=\frac{|\bar\Delta_{AB}|}{1.96\sqrt{\hat V_{AB}}},\qquad
\bar\Delta_{AB}=\frac{1}{m}\sum_j x_j .
\label{eq:R}
\end{equation}
We write $R$ when the pair is clear from context.
The numerator averages the gap over phrasings. The denominator uses the variance of a
single reported gap, measured with one wording on a new sample of items. This variance
has an item part and a wording part, estimated as
\[
\hat V_{AB}=\tfrac{1}{m}\operatorname{tr}\hat C
+\max\!\big\{0,\;s_x^2-\tfrac{1}{m-1}\operatorname{tr}(J\hat C)\big\}.
\]
Here $\hat C$ is the covariance matrix of $(x_0,\ldots,x_{m-1})$ under item sampling,
estimated with video-level clustering because questions from the same video are
dependent. The \emph{item part},
$\frac{1}{m}\operatorname{tr}\hat C$, is the item-sampling variance of one phrasing's
gap, averaged over phrasings.

The \emph{wording part} starts from
$s_x^2=\frac{1}{m-1}\sum_j(x_j-\bar\Delta_{AB})^2$, which measures how much the gaps
differ across phrasings. This spread also includes item-sampling noise.
We estimate its contribution by $\frac{1}{m-1}\operatorname{tr}(J\hat C)$, where
$J=I-\mathbf{1}\mathbf{1}^{\top}/m$. We subtract this contribution to estimate the
variation due to wording alone. If the remainder is negative, we set it to zero.
This adjustment can only increase $\hat V_{AB}$ and therefore lower $R$ relative to
leaving the remainder negative. A pair meets the resolution criterion when $R>1$,
but this does not establish selector superiority. Failure to meet the criterion does
not establish equivalence either.

\subsection{A coverage-matched randomization test}
\label{sec:crt}

We propose a per-selector test for cases where pairwise comparisons remain unresolved.
The test asks whether a selector outperforms random frames drawn from the same parts
of the video. Each video's frame pool is divided into $H$ equal-width time bins.
Let $k_h$ be the number of frames selector $A$ places in bin $h$. A
\emph{coverage-matched draw} selects random frames while keeping the same number of
frames per time bin as selector $A$. In each bin $h$, it samples $k_h$ frames
uniformly at random without replacement, independently for each video--question pair and draw (Fig.~\ref{fig:crt}a).

Let $T$ be selector $A$'s accuracy on the $N$ evaluated items. Let $T_1,\ldots,T_M$
be the accuracies of $M$ coverage-matched draws, each evaluated on the same items
using the same answerer. The test's $p$-value is
\begin{equation}
p=\frac{1+\#\{r: T_r\ge T\}}{M+1}.
\label{eq:crt}
\end{equation}
The null hypothesis treats selector $A$'s frame choices within each bin as a uniform
draw with the same frame count. Under this null and Assumption~\ref{ass:det}, the
accuracies $T,T_1,\ldots,T_M$ are exchangeable. The resulting $p$-value is valid at
any $N$ and any number of draws $M$~\cite{phipson2010permutation}. Ties with $T$ only
make the test conservative.
The evaluated items remain fixed, and the random frame draws are the only source of
randomness. The test therefore requires neither a rival selector nor assumptions
about how the items were sampled. For a deterministic selector, the null provides a
reference model for its within-bin choices rather than describing how it selects
frames.

The bin count $H$ controls how closely random draws match $A$'s temporal coverage.
A rejection supports better within-bin frame selection on the evaluated items with
the same answerer. It does not compare selectors or establish that $A$'s temporal
coverage itself helps. Failure to reject does not show that $A$ is no better than random.

\section{Experimental Setup}
\label{sec:exp}

\subsection{Models and datasets}
LLaVA-Video-7B~\cite{zhang2025llavavideo} answers LVB validation
questions~\cite{wu2024longvideobench} through an lmms-eval-based
harness~\cite{anon2025lmmseval} using greedy decoding, a fixed seed and no subtitles.
The \emph{main comparison} evaluates all $28$ selector pairs on the $976$
non-degenerate validation questions from $395$ videos, using $k=64$ frames and the
original question wording. The remaining $361$ questions are excluded as degenerate.
Their videos have at most $60$ frames at 1\,fps, so all selectors return the same frames.
Sensitivity is certified using uniform, random-A, AKS, BOLT and MDP$^3$.
Random-B enters neither the certificate nor its test.
The same questions are also evaluated at $k\in\{8,16,32\}$. AKS is omitted at $k=8$
and $k=16$ because its released settings require at least $32$ frames.
Random-A, random-B, Q-Frame and FOCUS are evaluated with three seeds at these lower
budgets and one seed at $k=64$.
The \emph{rewrite study} samples $500$ of the $1{,}337$ LVB validation questions at
random within video-duration quartiles. The initial sample includes $365$
non-degenerate questions. The final set contains $471$ questions with complete rewrite
packs, including $348$ non-degenerate questions. Each pack contains the original
question and five accepted rewrites, with five consecutive cross-overs per selector.
Qwen3.5-9B~\cite{qwen2026qwen35} is also evaluated on this study, including the
cross-over calls.

On Video-MME long~\cite{fu2025videomme}, the original-wording comparison uses $300$
questions sampled randomly, one per video. The rewrite study uses the $268$ questions
with five accepted rewrites.

\subsection{Selectors and question rewrites}
The three query-blind selectors are uniform, random-A and random-B. Each random
selector draws one $k$-frame set per video. The five query-aware selectors are
AKS~\cite{tang2025aks}, BOLT~\cite{liu2025bolt}, MDP$^3$~\cite{sun2025mdp3},
Q-Frame~\cite{zhang2025qframe} and FOCUS~\cite{zhu2026focus}.
All eight select from the same frame pool sampled at 1\,fps. Selector versions and
adaptations are described in the supplementary material.
Rewrites are generated by \texttt{gpt-5.6-sol} and checked for meaning preservation
by \texttt{gpt-5.6-terra}. Each retained item includes the original question and five
accepted rewrites. Figure~\ref{fig:crossover} shows one rewrite pair.
Every run is scored using both strict regex extraction and constrained-letter scoring.
The strict regex parses the generated text, while constrained-letter scoring selects
the option letter with the highest logit at the first generated position.

\subsection{Evaluation protocol and controls}
The \emph{needle set} contains $419$ items from the L1-Perception level of LVB with one
annotated evidence moment and five accepted rewrites. Of these, $149$ come from the
rewrite study and $270$ from the rest of the validation split. Frame choice is
expected to matter most on these questions. A pair meets the resolution criterion
on this set when $R>1$ under both extractors.

In the cross-over, the three query-blind selectors reuse the same frames; none of
the $5{,}220$ repeated calls changes the answer for either model.
A blind control answers the questions without frames.

The randomization test described in Sec.~\ref{sec:crt} evaluates uniform and the
five query-aware selectors using $H=16$ bins and $M=119$ draws per selector.
It uses the $365$ non-degenerate questions from the rewrite study's initial
$500$-question sample, with their original wording.
The $p$-values are Holm-corrected over the six selectors.
FOCUS is the only selector that passes at $M=119$, so its test is extended to
$M=599$ total draws. An \emph{evidence-bin oracle} provides a positive control for
the test. It starts from uniform's frames and replaces those in the bin containing
the annotated evidence moment with the same number of frames closest to that moment.
The oracle is evaluated with the original wording on the $431$ items that have a single
annotated evidence moment. They comprise the $419$ needle-set items and $12$ items
without five accepted rewrites.

\subsection{Statistical methods}
Confidence intervals for accuracy gaps and $\hat\pi$ are estimated using
a paired BCa bootstrap over items~\cite{efron1987bca}. Pairwise accuracy differences
are tested using the exact McNemar test~\cite{mcnemar1947} with Holm
correction~\cite{holm1979} across all $28$ selector pairs. The five comparisons of
query-aware selectors against uniform sampling are Holm-corrected separately.

To account for dependence between questions from the same video, the main comparison
is also evaluated using video-level sign-flip tests.

For the channel excess reported in Table~\ref{tab:chan}, each question's contribution
is averaged over its five cross-overs before applying a one-sided question-level
sign-flip test. Holm correction is applied across the five query-aware selectors
separately for each model and benchmark. A video-level sign flip gives the same Holm
decisions.

To assess how often $R>1$ occurs by chance, a matched null preserves the deciding set
under each phrasing. A single random sign is applied to all paired differences from
the same question, and $R$ is recomputed. The procedure is repeated $10^4$ times for
each of the $27$ selector pairs excluding random-A versus random-B.
We report $R$ as a point estimate without a confidence interval. Video-clustered
bootstrap intervals for single pairs near $R=1$ span roughly $0.2$ to $1.6$, so we
interpret the number of pairs with $R>1$ rather than individual values.

\section{Results}
\label{sec:results}

Unless stated otherwise, results are for LLaVA-Video-7B on LVB at $k=64$ using
strict regex extraction. The deciding sets are identical under both extractors for all
$28$ selector pairs.

\begin{table}[t]
\centering
\resizebox{\columnwidth}{!}{%
\begin{tabular}{@{}lrcc@{}}
\toprule
 & & \textbf{certified} & \textbf{all-8} \\
\textbf{Benchmark} & $N$ & \textbf{sensitive} $\hat\pi$ & \textbf{invariant} \\
 & & \emph{[95\% CI]} & \emph{share} \\
\midrule
LVB   & $976$ & $0.378$ \emph{[0.346, 0.407]} & $0.534$ \\
Video-MME long   & $300$ & $0.390$ \emph{[0.333, 0.440]} & $0.550$ \\
\bottomrule
\end{tabular}}
\caption{\textbf{Sensitivity certificate}, at
$k{=}64$ (main comparison). $\hat\pi$ is certified over five selectors, with a BCa
item-bootstrap interval. The invariant share counts items where all eight selectors agree.}
\label{tab:cap}
\end{table}

\begin{table}[t]
\centering
\resizebox{\columnwidth}{!}{%
\begin{tabular}{@{}l rr r rrr r@{}}
\toprule
 & \multicolumn{2}{c}{\textbf{gap (pts)}} & & \multicolumn{3}{c}{\textbf{SD (pts)}} & \\
\cmidrule(lr){2-3}\cmidrule(lr){5-7}
\textbf{Pair} & $\Delta$ & $\bar\Delta$ & $n_d/N$ &
item & wording & joint & $R$ \\
\midrule
Uniform vs.\ AKS       & $-1.44$ & $-2.20$ & $0.135$ & $1.98$ & $0.00$ & $1.98$ & $0.57$ \\
Uniform vs.\ Q-Frame   & $-1.72$ & $-2.16$ & $0.178$ & $2.26$ & $0.92$ & $2.44$ & $0.45$ \\
AKS vs.\ MDP$^3$       & $+1.72$ & $+2.25$ & $0.138$ & $2.02$ & $0.16$ & $2.03$ & $0.57$ \\
AKS vs.\ FOCUS         & $-2.59$ & $-0.91$ & $0.164$ & $2.07$ & $0.00$ & $2.07$ & $0.22$ \\
Uniform vs.\ FOCUS     & $-4.02$ & $-3.11$ & $0.184$ & $2.29$ & $1.39$ & $2.68$ & $0.59$ \\
Random-B vs.\ FOCUS    & $-4.31$ & $-4.79$ & $0.152$ & $2.12$ & $1.38$ & $2.53$ & $0.97$ \\
\midrule
Random-A vs.\ random-B & $0.00$ & $+1.34$ & $0.126$ & $2.09$ & $0.00$ & $2.09$ & $0.33$ \\
\bottomrule
\end{tabular}}
\caption{\textbf{What a reported gap is made of}, rewrite study ($N{=}348$),
LVB, $k{=}64$: five example pairs and the pair with the largest $R$
(random-B vs.\ FOCUS); all $28$ pairs are in the supplement.
$\Delta$ is A$-$B on the original wording, $\bar\Delta$ the mean over all six
phrasings. The item and wording SDs are the square roots of the two parts of
$\hat V$, the joint SD is $\sqrt{\hat V}$, and
$R=|\bar\Delta|/(1.96\cdot\text{joint SD})$. A wording SD of
$0$ means that the spread across phrasings is no larger than its item-sampling part.
The last row, two
random selectors, shows the values when there is nothing to detect. Under the matched
null, $R>1$ in $0.78\%$ of draws on average and at most $1.74\%$ over the $27$ other
pairs.}
\label{tab:main}
\end{table}

\subsection{Small deciding sets and limited separation at 64 frames}
\label{sec:res-small}

\begin{figure}[t]
\centering
\includegraphics[width=\columnwidth]{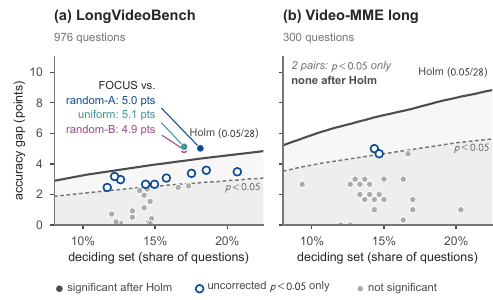}
\caption{\textbf{The gap needed for significance grows with the deciding set.} Each point
is one of the $28$ selector pairs on (a) LVB and (b) Video-MME long (LLaVA-Video-7B,
$k{=}64$, original wording) and shows its absolute accuracy gap against the share of
questions in its deciding set. The curves mark the exact McNemar boundary for that many
decisive items, at $p{=}0.05$ (dashed) and at $0.05/28$, the first Holm step (solid),
smoothed over neighbouring deciding-set sizes. Point fill shows the recorded test
decision.}
\label{fig:gap}
\end{figure}

Across the $28$ pairs in the main comparison, deciding sets contain
$11.7$--$20.7\%$ of the $976$ non-degenerate questions. Only three pairs differ
significantly after Holm correction, all favouring FOCUS over the query-blind
baselines. Its leads over uniform, random-A and random-B are $5.12$, $5.02$ and
$4.92$ percentage points, respectively, while no pair of query-aware selectors
differs significantly. Video-level sign-flip tests identify the same three significant
pairs. When Holm correction is applied separately to the five query-aware-versus-uniform
comparisons, FOCUS, BOLT and Q-Frame outperform uniform significantly
(Fig.~\ref{fig:gap}; certificate in Table~\ref{tab:cap}).

The bound $n_d/N\le\hat\pi$ holds for all $13$ pairs involving Q-Frame or FOCUS.
Across these
pairs, $78.2\%$ of decisive pair--question cases fall within the certified set, with
an interval of $72.8$--$82.8\%$. FOCUS shares AKS's frame scorer, so this is not a
fully independent check.
Over all eight selectors the sensitive share is $0.466$, and adding the eighth
selector still raises it by $1.9$ points on average.

Without frames, the model answers $41.1\%$ of the $976$ questions correctly,
consistent with previous reports of language priors in video QA
benchmarks~\cite{feng2025vbenchcomp}. These questions are less often certified as
sensitive, with $\hat\pi=0.249$ compared with $0.468$ for questions answered
incorrectly without frames. The difference is $0.22$, with an interval of
$0.16$--$0.28$.

No pair reaches $R>1$ on the $348$ rewrite-study questions with LLaVA. The highest
value is $R=0.966$ for random-B versus FOCUS, as reported
in Table~\ref{tab:main}. Results for Qwen are reported in Sec.~\ref{sec:res-wording}.
The matched-null check finds that $R>1$ rarely occurs by chance, but does not measure
how often the criterion is met when a nonzero gap is present.

\begin{table}[t]
\centering
\small
\setlength{\tabcolsep}{5pt}
\begin{tabular}{@{}lccccc@{}}
\toprule
 & \multicolumn{4}{c}{\textbf{LLaVA-Video-7B}} & \textbf{Qwen} \\
\cmidrule(lr){2-5}\cmidrule(lr){6-6}
\textbf{Selector} & $\hIsel$ & $\hIans$ & \textbf{excess} & $\hat\iota_{\mathrm{tot}}$ & \textbf{excess} \\
\midrule
\multicolumn{6}{@{}l}{\emph{query-blind: $\Isel=0$ by construction}}\\
\quad Random-A & $0.000$ & $0.124$ & $-0.124$ & $0.124$ & $-0.115$ \\
\quad Random-B & $0.000$ & $0.113$ & $-0.113$ & $0.113$ & $-0.141$ \\
\quad Uniform  & $0.000$ & $0.121$ & $-0.121$ & $0.121$ & $-0.111$ \\
\addlinespace[1pt]
\multicolumn{6}{@{}l}{\emph{query-aware: $\Isel$ measured}}\\
\quad AKS~\cite{tang2025aks}           & $0.101$ & $0.107$ & $-0.007$ & $0.148$ & $+0.002$ \\
\quad BOLT~\cite{liu2025bolt}          & $0.155$ & $0.116$ & $+0.040^{\dagger}$ & $0.199$ & $+0.029^{\dagger}$ \\
\quad MDP$^3$~\cite{sun2025mdp3}       & $0.106$ & $0.118$ & $-0.012$ & $0.156$ & $+0.013$ \\
\quad Q-Frame~\cite{zhang2025qframe}   & $0.083$ & $0.093$ & $-0.010$ & $0.130$ & $+0.001$ \\
\quad FOCUS~\cite{zhu2026focus}        & $0.113$ & $0.097$ & $+0.016$ & $0.151$ & $+0.033^{\dagger}$ \\
\bottomrule
\end{tabular}
\caption{\textbf{Where phrasing instability comes from}, per selector (rewrite study):
how often the answer changes between two consecutive phrasings, over $348$ questions
and $5$ phrasing pairs ($1{,}740$ comparisons per selector). $\hIsel$ counts changes
caused by the frames, $\hIans$ changes caused by the wording given to the answerer,
and $\hat\iota_{\mathrm{tot}}$ changes in the normal pipeline.
Excess is $\hIsel-\hIans$, computed before rounding. The last column repeats the
excess with Qwen3.5-9B answering the same inputs. A dagger marks an
excess significantly above zero (one-sided, Holm-corrected over the five query-aware
selectors, $p<0.05$).}
\label{tab:chan}
\end{table}

The number of significant pairs changes with the frame budget. Across the three
seeds, $9$--$10$ pairs differ significantly after Holm correction at $k=8$, and
$9$--$12$ at $k=16$. These budgets include $21$ pairs because AKS is not evaluated
below $32$ frames. At $k=32$, the count ranges from $2$ to $7$ of $28$ pairs,
compared with $3$ of $28$ at $k=64$. Rankings also change with the budget. BOLT ranks
third at $k=64$ with $58.0\%$ accuracy but falls below uniform at $k=8$, scoring
$49.8\%$ compared with uniform's $51.5\%$.

On the $300$ Video-MME long questions, the certified sensitive share is
$\hat\pi=0.390$, with an interval of $0.333$--$0.440$. Deciding sets contain
$9.3$--$20.3\%$ of the questions, and no pair differs significantly after Holm
correction despite a minimum uncorrected $p$-value of $0.032$. As on LVB, the bound
$n_d/N\le\hat\pi$ holds for all $13$ pairs involving Q-Frame or FOCUS.
On the $268$ questions with five accepted rewrites, no pair reaches $R>1$. The highest
value is $R=0.993$ for MDP$^3$ versus Q-Frame. Under the
matched null, the proportion of repetitions with $R>1$ averages $0.53\%$ across
pairs and reaches a maximum of $1.23\%$.

\subsection{Item sampling affects rankings more than rewording}
\label{sec:res-wording}

Meaning-preserving rewording changes accuracy gaps between selectors. Across the six
phrasings, $\mathrm{SD}_{\mathrm{phr}}$ ranges from $0.82$ to $2.47$ percentage points.
After removing its item-sampling part, the wording SD ranges
from $0$ to $1.96$ points over the $28$ pairs ($0$ for $13$ pairs) and is below the
item SD ($1.91$--$2.42$ points) in every pair (Table~\ref{tab:main} and supplement).
Deciding-set membership also changes across phrasings.
Averaged over phrasing pairs, the overlap ranges from $0.25$ to $0.50$ of the union,
corresponding to a Jaccard distance of $0.50$--$0.75$.

Kendall's $\tau$ measures agreement between rankings, with $\tau=1$ indicating
identical rankings. Across phrasings, the eight-selector rankings have a mean
Kendall's $\tau$ of $0.61$ and a minimum of $0.37$. AKS and FOCUS each rank first in
two phrasings, Q-Frame ranks first in one, and AKS and FOCUS tie in the remaining one.
Item resampling affects rankings more than rewording. Across $1{,}000$ random splits
of the $348$ questions into two halves, rankings from different halves under the same
wording have mean $\tau=0.146$, compared with $0.446$ for different wordings of the
same half. The latter comparison shares the same questions, which increases ranking
agreement. Rankings from different halves under different wordings have mean
$\tau=0.177$.

The balance between selector- and answerer-channel disagreement varies across
selectors, as shown in Table~\ref{tab:chan}. With LLaVA on LVB, only BOLT has a
selector-channel rate significantly above its answerer-channel rate. For AKS,
MDP$^3$ and Q-Frame, the answerer-channel rate is higher.
On Video-MME, rankings also vary across wordings, with mean Kendall's $\tau=0.55$.
Only BOLT has a significant selector-channel excess of $+0.034$ with a Holm-adjusted
$p$ of $0.0375$.
With frames held fixed, rewording changes $10$--$12\%$ of answers.

With Qwen3.5-9B answering the same frame selections and rewrites,
$\mathrm{SD}_{\mathrm{phr}}$ ranges from $1.02$ to $2.98$ percentage points.
The Jaccard distance ranges from $0.47$ to $0.74$, and mean Kendall's $\tau$ is $0.55$.
AKS ranks first in three phrasings, while FOCUS, MDP$^3$ and BOLT each rank first in
one. BOLT and FOCUS have significantly positive selector-channel excesses of $+0.029$
and $+0.033$, respectively, as reported in Table~\ref{tab:chan}. For AKS, MDP$^3$ and
Q-Frame, the estimated excess stays within $0.013$ of zero.
No pair meets the resolution criterion under both extractors. All $28$ pairs have
$R<1$ under constrained-letter scoring, compared with $27$ under strict regex
extraction. The exception is random-B versus AKS, which reaches $R=1.04$ under strict
extraction but $0.982$ under constrained scoring. Using strict extraction, the
proportion of matched-null repetitions with $R>1$ averages $0.83\%$ across pairs and
reaches a maximum of $1.82\%$.

To audit meaning preservation, one author labeled one accepted rewrite from each of
$200$ randomly sampled items, mixed with $50$ unmarked meaning-changing rewrites. The
author found no meaning change among the $200$ (Wilson $95\%$ upper bound $1.9\%$) and
detected $48$ of the $50$ controls, while \texttt{gpt-5.6-terra} rejected all $50$.
These controls involved simple edits and changed the model's answer in $50\%$ of
cases, compared with $11.5\%$ for accepted rewrites. The $95\%$ confidence interval
for the difference is $24$--$53$ percentage points.

\subsection{Higher resolution on single-moment questions}
\label{sec:res-r}

On the $419$ needle-set questions, $16$ of the $27$ selector pairs excluding random-A
versus random-B meet $R>1$ under both extractors. Their absolute mean accuracy gaps
across the six phrasings range from $3.8$ to $9.7$ percentage points. The highest
ratio is $R=2.548$ for random-B versus Q-Frame, compared with $R=0.408$ for random-A
versus random-B. Random $348$-question subsets, the rewrite study's size, still
give $12$ to $16$ such pairs ($95\%$ range).

Twelve of these sixteen pairs compare a query-aware selector with a query-blind
baseline. AKS, MDP$^3$, Q-Frame and FOCUS each meet the criterion against uniform and
both random subsets, with accuracy gaps favouring the query-aware selector.
BOLT meets the criterion against none of the three query-blind baselines.
The remaining four pairs involve query-aware selectors, with gaps favouring AKS,
Q-Frame and FOCUS over BOLT, and Q-Frame over MDP$^3$. Under the matched null, the
proportion of repetitions with $R>1$ reaches at most $2.16\%$ for any pair.
These results describe resolution rather than multiplicity-corrected evidence of
selector superiority.

\begin{figure}[t]
\centering
\includegraphics[width=\columnwidth]{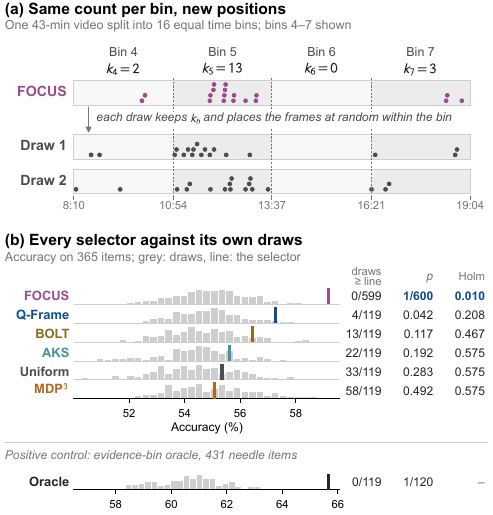}
\caption{\textbf{Coverage-matched randomization test}, LVB, $k{=}64$, $16$ bins.
\emph{(a)}~FOCUS's frames and two coverage-matched draws in four of the $16$ time
bins of one item. \emph{(b)}~Each selector's accuracy (line) against its own draws
(grey), with the number of draws at or above it, $p$ (Eq.~\eqref{eq:crt}) and the
Holm-adjusted $p$. Only FOCUS passes (blue). The bottom row shows the evidence-bin
oracle as a positive control. Both extractors give identical accuracies.}
\label{fig:crt}
\end{figure}

\subsection{FOCUS passes the coverage-matched test on LVB}
\label{sec:res-crt}

The evidence-bin oracle passes the test. Its accuracy of $65.66\%$ exceeds all of
its random draws, which reach at most $63.57\%$ (Fig.~\ref{fig:crt}b). This gives
$p=1/120$, which is small enough to pass Holm correction over six selectors.

FOCUS passes after Holm correction. Its accuracy
exceeds the mean of its random draws by $4.2$ percentage points, and none of its
$599$ draws reaches it, giving $p=1/600$ and a Holm-adjusted $p=0.01$.
Its lead over the best random draw is only $0.55$ percentage points, equivalent to
two questions. Q-Frame has an uncorrected $p=0.042$, but neither it nor the other
four selectors passes after correction. These results support FOCUS's within-bin
selections over coverage-matched random sampling on the evaluated questions.
The test does not distinguish the other selectors from their random references at
this sample size.

\section{Discussion and Limitations}
\label{sec:discussion}

Accuracy gaps should be reported together with the questions that produce them and
the uncertainty around them. For each selector pair, we recommend reporting the
sample size after excluding degenerate items, the deciding-set size $n_d$ with its
directional counts $n_{10}$ and $n_{01}$, the exact McNemar $p$-value with its
multiple-comparison family stated, a video-clustered paired interval for
$\Delta_{AB}$ and accuracy without frames. For query-aware selectors, reporting
should also cover $\mathrm{SD}_{\mathrm{phr}}$ across at least five rewrites, the
wording part of $\hat V$, the resolution ratio $R$ and the two cross-over channels.

\noindent\textbf{Limitations.}
Our wording analyses and $R$ use $k=64$ and the subsets of Sec.~\ref{sec:exp}; the
second answerer, Qwen, is evaluated only on the LVB rewrite study and receives the
same selections and rewrites. $R$ treats selector seeds as fixed, and video-clustered
inference is used for the main comparison and $R$. The randomization test and its
positive control are run on LVB; other benchmarks and bin counts are left to future
work. The rewrite audit was done by one author, a non-native English speaker who was
not blind to the aggregate results, so it gives neither inter-annotator agreement nor
a miss rate for subtle meaning changes.

Inputs, prompts, configurations and analysis code will be released.

\noindent\textbf{Conclusion.}
At $64$ frames, deciding sets contain $9$--$21\%$ of questions, and after Holm
correction over all $28$ pairs only FOCUS's leads over query-blind baselines on LVB
remain significant. On LVB, gaps exceed item-and-wording uncertainty for most pairs
on single-moment questions but for none on general questions. The
coverage-matched test, passed only by FOCUS, assesses selectors left unresolved by
pairwise comparisons. Selector papers should report deciding-set sizes, paired
uncertainty and wording controls.

\section*{LLM Usage Statement}
LLMs were used in the experiments, code development and writing. Question rewrites
were generated by \texttt{gpt-5.6-sol} and checked for meaning preservation by
\texttt{gpt-5.6-terra}, as described in Sec.~\ref{sec:exp}. An author audited one
accepted rewrite for each of $200$ sampled items.

Claude (Anthropic), used through Claude Code, assisted with experiment, analysis and
figure code, literature searches, and drafting and editing the paper and
supplementary material. It also assisted in drafting the proofs of
Proposition~\ref{thm:cap}, Corollary~\ref{cor:se} and Proposition~\ref{prop:chan}.
The authors take full responsibility for all claims, numbers and citations.

{
    \small
    \bibliographystyle{ieeenat_fullname}
    \bibliography{main}
}

\end{document}